\documentclass[conference]{IEEEtran}
\IEEEoverridecommandlockouts
\usepackage{cite}
\usepackage{import}
\usepackage{amsmath,amssymb,amsfonts}
\usepackage{algorithmic}
\usepackage{graphicx}
\usepackage{textcomp}
\usepackage{xcolor}
\usepackage{hyperref}
\usepackage{gensymb}
\usepackage[font=footnotesize]{caption}
\usepackage{float}
\usepackage{eso-pic}

\def\BibTeX{{\rm B\kern-.05em{\sc i\kern-.025em b}\kern-.08em
    T\kern-.1667em\lower.7ex\hbox{E}\kern-.125emX}}
\begin{document}

\title{Bridging the Training-Inference Gap in Steady-State Solar Wind Neural Surrogates}

\author{
\IEEEauthorblockN{Reza Mansouri\IEEEauthorrefmark{1},
Vignesh Kumar Pandian Sathia\IEEEauthorrefmark{1},
Sukirti Bhattarai\IEEEauthorrefmark{1}}
\IEEEauthorblockN{
Dustin J. Kempton\IEEEauthorrefmark{1},
Pete Riley\IEEEauthorrefmark{2}
and Rafal A. Angryk\IEEEauthorrefmark{1}}
\IEEEauthorblockA{\IEEEauthorrefmark{1}Dept. of Computer Science, Georgia State University, Atlanta, GA, United States}
\IEEEauthorblockA{\IEEEauthorrefmark{2}Predictive Science Inc., San Diego, CA, United States}
\IEEEauthorblockA{Email: rmansouri1@gsu.edu}
}

\maketitle
\AddToShipoutPictureBG*{%
  \AtPageLowerLeft{%
    \put(\LenToUnit{0.68in},\LenToUnit{0.55in}){%
      \parbox{\textwidth}{\footnotesize
    Accepted in the 2026 IEEE International Conference on Big Data (BigData).\\© 2026 IEEE.  Personal use of this material is permitted.  Permission from IEEE must be obtained for all other uses, in any current or future media, including reprinting/republishing this material for advertising or promotional purposes, creating new collective works, for resale or redistribution to servers or lists, or reuse of any copyrighted component of this work in other works.
      }%
    }%
  }%
}

\begin{abstract}
Machine learning surrogates offer a computationally efficient alternative to physics-based solar wind simulations. However, autoregressive models can accumulate errors because their predictions become inputs to subsequent steps. In this work, we investigate push-forward training for an autoregressive Spherical Fourier Neural Operator (SFNO) that propagates steady-state solar wind radial velocity from $\mathbf{30\,\text{R}_{\odot}}$ to $\mathbf{\approx1~\text{AU}}$. Unlike teacher forcing, which uses ground-truth inputs during training, push-forward training progressively exposes the model to its own predictions. Experiments using the Magnetohydrodynamics Algorithm outside a Sphere (MAS) model's simulation data show that push-forward training substantially reduces prediction error and improves spatial agreement compared with teacher forcing and the physics-reduced baseline model, Heliospheric Upwinding eXtrapolation (HUX). The results demonstrate that training with model-generated inputs can improve the stability of autoregressive neural surrogates for long-range solar wind propagation. The source code and additional visual results are available at \url{https://github.com/rezmansouri/pf-sfno}.

\end{abstract}

\begin{IEEEkeywords}
Surrogate Modeling, Solar Wind, Spherical Fourier Neural Operator (SFNO), Autoregressive Modeling, Push-Forward Training, Teacher Forcing
\end{IEEEkeywords}

\section{Introduction}

The solar wind is a continuous outflow of charged particles from the Sun that shapes the heliosphere and carries the solar magnetic field throughout the solar system. Its variable structure, including fast and slow streams and transient events such as coronal mass ejections (CMEs), can affect satellites, communication systems, and power infrastructure near Earth \cite{nasasolarwind, nrc2009}. Accurate modeling of solar-wind propagation is therefore an important component of space weather research.

\begin{figure}[!t]
    \centering
    \includegraphics[width=1\linewidth]{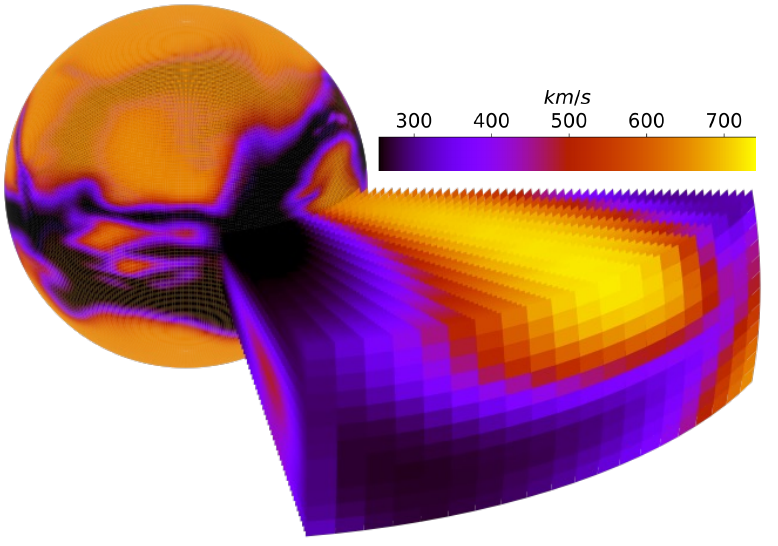}
    \caption{Solar wind radial velocity propagation from inner boundary at $30\,\rm{R}_{\odot}$ to $1.1\,\mathrm{AU}\approx236\,\rm{R}_{\odot}$ for Carrington Rotation 2239 from a MAS simulation (not drawn to scale). The spiral results from solar rotation and represents the large-scale structure of the heliosphere.
}

    \label{fig:mas_1}
    
\end{figure}

Several numerical models have been developed to propagate the solar wind from the Sun to Earth (1~AU), ranging from ballistic methods \cite{nolte1973,neugebauer1998} and kinematic models \cite{argepizzo} to reduced-physics approaches such as Heliospheric Upwinding eXtrapolation (HUX) \cite{hux1}. More detailed three-dimensional magnetohydrodynamic (MHD) models (see Fig.~\ref{fig:mas_1}), including the Magnetohydrodynamics Algorithm outside a Sphere (MAS) \cite{mas}, ENLIL \cite{enlil}, the Alfvén Wave Solar Model (AWSoM) \cite{awsom}, and MS-FLUKSS \cite{ms-flukss}, represent heliospheric plasma dynamics but require substantial computational resources. This computational cost limits their use for applications needing many simulations, such as ensemble forecasting and uncertainty analysis \cite{gramacy2020surrogates,mays2015:ensemble,riley2012:geoeffectiveness}.

Machine learning surrogates offer a computationally efficient alternative to expensive numerical simulations. Neural operators~\cite{operator, neuralop2} learn mappings between functions, making them suitable for high-dimensional physical fields. Such approaches provide a promising framework for modeling solar wind dynamics and reducing the computational cost of numerical propagation.

Autoregressive prediction, however, introduces a training-inference gap. During training, teacher forcing~\cite{teacher1,teacher2} provides ground-truth inputs at each prediction step, whereas inference requires the model to use its own predictions. Errors can therefore propagate and accumulate throughout long rollouts. This issue has been studied in sequential learning and neural PDE surrogates, including through the push-forward training strategy \cite{pushforward,mccabe2023}.

In this work, we investigate push-forward training for an autoregressive Spherical Fourier Neural Operator (SFNO)~\cite{bonev:sfno} surrogate of steady-state solar-wind radial velocity. We evaluate its effect on prediction accuracy and error accumulation using MAS~\cite{mas} simulations, comparing it with teacher-forced SFNO and the HUX-f baseline \cite{hux1} over propagation from $30\,\rm{R}_{\odot}$ to 1.1~AU.

\section{Background}
\label{sec:background}

Data-driven approaches have increasingly been explored as computationally efficient alternatives to physics-based solar-wind models. Issan and Kramer~\cite{issan:kramer} introduced shifted operator inference, a reduced-order modeling approach designed for the advection-dominated structure of the solar wind. Using MAS and HUX simulations, their method exploits the translational structure produced by solar rotation to efficiently reproduce heliospheric solar-wind velocity fields. More recently, Reza and Faraji~\cite{reza:faraji} used recurrent reduced-order learning to reconstruct two-dimensional solar-wind plasma structures from sparse virtual probe measurements. Their results demonstrate the potential of reduced-order learning to recover spatial solar-wind structure from limited observations.

Data-driven methods have also been applied to solar flare forecasting using heterogeneous solar observations. Khani et al.~\cite{ziba1,ziba2} developed multimodal models combining magnetic polarity inversion line (MPIL) spatial maps and time-series features using convolutional and recurrent neural networks for flare prediction. These studies demonstrate the application of machine learning to complex solar phenomena.

Neural operators provide another approach for learning mappings between physical fields. Unlike conventional neural networks that learn mappings between fixed-dimensional vectors, neural operators learn mappings between function spaces, making them suitable for structured physical systems~\cite{operator, neuralop2}. The Fourier Neural Operator (FNO)~\cite{li:fno} parameterizes these mappings in Fourier space and has been applied to a range of PDE-based problems. Extensions of neural operators have also been used for scientific and astrophysical applications, including magnetic-field modeling and other high-dimensional physical systems~\cite{glfno,pino,pathak:fourcastnet}.

Recent work has begun applying neural operators directly to the solar wind. Sathia et al.~\cite{vignesh} use a Local Neural Operator~\cite{LNO} to reconstruct a multi-field magnetohydrodynamic state at $30\,\rm{R}_{\odot}$ from radial velocity and radial magnetic field. Their model reconstructs non-radial velocity and magnetic-field components, current density, density, and pressure, demonstrating the use of neural operators for multi-field solar-wind boundary reconstruction. These approaches complement surrogate models that instead learn the outward propagation of the heliospheric state.

The SFNO~\cite{bonev:sfno} extends the FNO framework to spherical domains using spherical harmonic transforms, providing a representation suited to global fields while preserving rotational structure. In our previous work, we applied SFNO to steady-state solar-wind radial velocity and demonstrated its ability to serve as a data-driven surrogate for MAS simulations~\cite{reza1}. We subsequently introduced an autoregressive formulation that predicts a limited radial range and iteratively propagates the solution toward 1.1~AU~\cite{reza2}. While this approach improved prediction at larger radial distances, autoregressive propagation introduces a training-inference mismatch: teacher forcing supplies ground-truth inputs during training, whereas inference requires the model to use its own predictions. This mismatch can lead to accumulated errors over long rollouts~\cite{teacher1, teacher2,pushforward,mccabe2023}. In this work, we address this issue through push-forward training of the autoregressive SFNO.

\section{Methods}
\label{sec:methods}

\subsection{Dataset}
Our dataset consists of all available MAS simulation runs with a uniform grid size of (140, 110, 128) in ($r, \theta,\phi$), covering 598 Carrington rotations from February 1975 to January 2021. The dataset contains 1,089 simulations generated from different run configurations and observational boundary conditions in the sun's inertial frame. These include both polytropic and thermodynamic processes, which use the same MAS heliosphere code, with only the inner boundary condition differing, and therefore provide compatible data for the surrogate modeling task.

\begin{figure}[!t]
    \centering
    \includegraphics[width=1\linewidth]{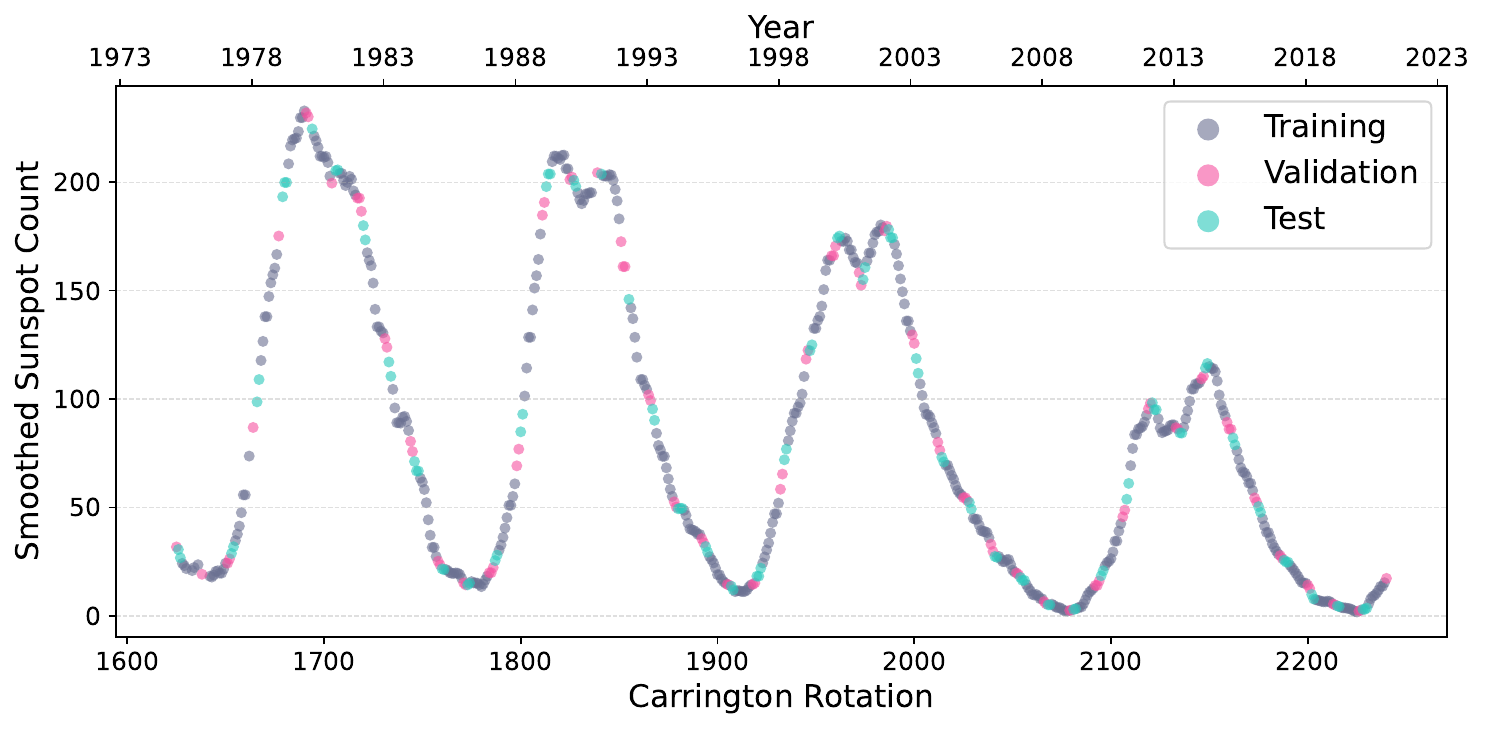}
    \caption{Carrington rotation assignments to the training, validation, and test sets based on two-month seasonal intervals, shown against the 13-month smoothed sunspot count. Distribution shows similar sunspot-count statistics across the three sets, providing comparable levels of solar activity.
}
    \label{fig:split}
\end{figure}

The simulations are divided into training, validation, and test sets using a 70/15/15\% split of the simulation runs. Carrington rotations are assigned based on two-month seasonal intervals, with January--February of every year used for validation, March--April for testing, and May--December for training. \emph{All simulation runs belonging to a given Carrington rotation are assigned exclusively to a single split, ensuring that no Carrington rotation is shared across the training, validation, and test sets.} This seasonal assignment was selected as the most suitable configuration for achieving the target split portions. The resulting splits also exhibit similar levels of solar activity, with mean sunspot numbers of $82.98$ for training, $81.25$ for validation, and $81.21$ for testing (see Fig.~\ref{fig:split}).

For preprocessing, the radial velocity field is log-transformed ($\ln$) to account for its broad dynamic range and then normalized independently at each radial shell using z-normalization. \emph{The normalization statistics are computed exclusively from the training set and then applied unchanged to the validation and test sets to prevent data leakage.} The resulting data are used to train models to extrapolate the solar wind from the inner boundary at $30\,\rm{R}_\odot$ toward 1.1~AU.

\subsection{Model Architecture}

We use an architecture inspired by the vanilla SFNO\cite{bonev:sfno}, which uses Spherical Harmonic Transform (SHT) to preserve symmetries and rotational equivariance. The model consists of an initial channel-wise Multilayer Perceptron (MLP) encoder $P_1$, a second MLP $P_2$ that incorporates grid embeddings, multiple SFNO blocks, and a decoder MLP $Q$. The grid embeddings consist of the relative input radius normalized with respect to the furthest radius, 1.1~AU, $\sin\theta$, $\sin\phi$, and $\cos\phi$. Since longitude is periodic over $[0,2\pi)$, both $\sin\phi$ and $\cos\phi$ are used to provide a continuous representation of longitude. Each function ranges from $[-1,1]$, but either function alone is ambiguous because different longitudes can produce the same value. Using both functions uniquely identifies the longitude while preserving the periodicity between $\phi=0$ and $\phi=2\pi$. These embeddings provide the model with explicit information about the spatial geometry of the input, particularly the radial position, which remains relevant despite the radial normalization applied during preprocessing. 

Based on the architecture evaluation in our previous work \cite{reza1}, we use 8 SFNO blocks with 256 hidden channels throughout the model. Similar to \cite{reza1,reza2}, we use 110 latitudinal modes and 64 longitudinal modes for the inputs to the Spherical Harmonic Transform (SHT) within the SFNO blocks. These choices follow the constraints imposed by Gauss--Legendre sampling and the Shannon--Nyquist sampling theorem\cite{gauss,shannon}, respectively. No tensor factorization is applied to the SFNO layers.

\begin{figure}[!b]
    \centering
    \includegraphics[width=1\linewidth]{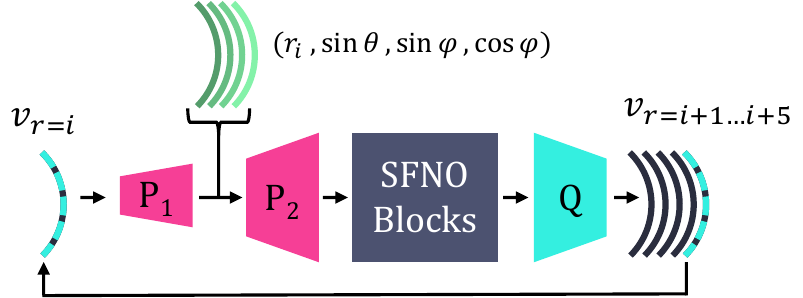}
    \caption{Autoregressive model architecture. The input $v_{r=i}$ is encoded with grid embeddings ($P_1 \ \&\ P_2$) and processed through the SFNO blocks and decoder $Q$ to predict the next five radial shells, $v_{r=i+1\ldots i+5}$. During inference, the last shell in the prediction is fed back as input for the next step.
}
    \label{fig:model}
\end{figure}

Following the predictive horizon identified in our previous work \cite{reza2}, the model advances radially by using $v_{r=i}$ to generate a five-shell prediction spanning $v_{r=i+1,\ldots,i+5}$. The predicted shells are then used sequentially to continue the radial propagation, with the final shell providing the input for the next step. The overall architecture is shown in Fig.~\ref{fig:model}.

\subsection{Training Strategies}

\subsubsection{Teacher forcing}

Similar to \cite{reza2}, in our autoregressive setting, teacher forcing uses the ground-truth radial velocity as the input to each successive prediction step rather than the model's previous prediction. Thus, given an input $v_{r=i}$, the model predicts the next five radial shells, after which the corresponding ground-truth shell is provided as the input for the following step. This process continues until the full radial domain is covered.

Teacher forcing is commonly used in sequential supervised learning because it provides the model with the correct input state at each step, preventing errors from earlier predictions from propagating through subsequent steps during training. This provides a more stable learning signal and allows the model to learn each prediction step directly from the ground-truth trajectory. However, the resulting training procedure differs from inference, where the model must instead operate on its own predictions. This difference creates a training-inference gap that becomes increasingly relevant as prediction errors accumulate during autoregressive propagation. Our previous work~\cite{reza2} used teacher forcing for autoregressive solar wind prediction and demonstrated its effectiveness for training the model.

\subsubsection{Push-forward}

Teacher forcing provides the model with the ground-truth state at each autoregressive step during training, while inference requires the model to use its own predictions as inputs. This difference creates a distribution shift between training and inference, allowing small prediction errors to accumulate during radial propagation. To reduce this training-inference gap, we adopt the push-forward training strategy introduced in~\cite{pushforward}.

\begin{figure}[!t]
    \centering
    \includegraphics[width=1\linewidth]{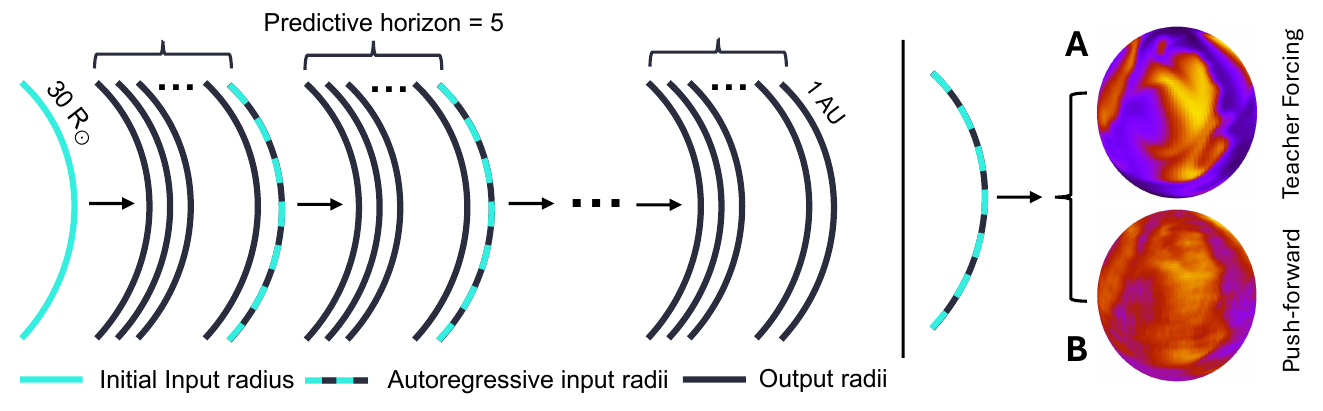}
    \caption{Autoregressive training approach. The model predicts a fixed number of radial shells per step until the full radial range is covered. During training, the autoregressive input is taken from the ground truth in teacher forcing (A) and sometimes from the model's own previous prediction in push-forward training (B).}
    \label{fig:autoregressive}
\end{figure}

During training, the input to each autoregressive step is selected between the ground-truth radial velocity and the model's previous prediction. With probability $p_{pf}$, the model's prediction is used as the input for the next step; otherwise, the corresponding ground-truth radial velocity is provided. Thus, for an input $v_{r=i}$, the model predicts $v_{r=i+1,\ldots,i+5}$, after which either the predicted or ground-truth shell is used to continue the radial propagation. This process is repeated until the full radial domain is predicted (see Fig.~\ref{fig:autoregressive}).

The push-forward probability $p_{pf}$ is gradually increased using a linear warmup over the first 20\% of training epochs, reaching a fixed value of $0.5$. This allows the model to initially learn from ground-truth inputs before progressively exposing it to the model-generated inputs encountered during inference. By training on both ground-truth and self-generated states, the model is exposed to the distribution of inputs it will encounter during autoregressive propagation, reducing its reliance on the idealized teacher-forced trajectory. This is intended to improve stability and limit error accumulation over long radial rollouts.

\subsubsection{Baseline Numeric Model (HUX-f)}

As a numerical baseline, we use the Heliospheric Upwind eXtrapolation (HUX) model~\cite{hux1}, a simplified physics model for propagating solar wind radial velocity $v_r$ beyond $30\,\rm{R}_\odot$. HUX assumes radial flow while neglecting pressure and gravity effects, enabling efficient radial propagation using upwind finite differences. We use the forward formulation, HUX-f, to propagate $v_r$ from $30\,\rm{R}_\odot$ to 1.1~AU and compare its results with the data-driven SFNO models trained under different strategies.

\subsection{Training and Experimental Setup}

The models are trained using a 3D relative $H^1$ loss described in Eq.~\ref{eq:h1_3d}.

\begin{align}
\mathcal{L}_{H^1}^{(3\mathrm{D})}
&= \frac{1}{BC}\sum_{b,c}
\frac{
\left[
\sum_{r,\theta,\phi}
\left(
|y-\hat{y}|^2
+
|\nabla y-\nabla\hat{y}|^2
\right)
\right]^{1/2}
}{
\left[
\sum_{r,\theta,\phi}
\left(
|y|^2+|\nabla y|^2
\right)
\right]^{1/2}
+\epsilon
}.
\label{eq:h1_3d}
\end{align}
where \(B\) is the batch size, \(C\) is the number of output channels, \(r\), \(\theta\), and \(\phi\) denote the radial, latitudinal, and longitudinal dimensions, respectively, \(y\) and \(\hat{y}\) are the ground truth and prediction, and \(\nabla\) denotes the spatial gradient over \((r,\theta,\phi)\).

\subsubsection{Optimization and Scheduling}

We train our models for up to 150 epochs using the AdamW optimizer, with an initial learning rate of $8\times10^{-4}$, weight decay of $10^{-4}$, and $\beta_1=0.9$ and $\beta_2=0.95$. We apply gradient clipping with a maximum gradient norm of 1. The learning rate is linearly warmed up over the first 15 epochs (10\% of total). After warm-up, the learning rate is reduced by a factor of two when the validation loss does not improve for 10 consecutive epochs. Training uses early stopping with a patience of 30 epochs based on the validation loss. Batches contain complete samples, which are propagated block by block. Gradients are computed at each radial step with graph detachment during push-forward, and model parameters are updated after the full radial rollout.

\subsubsection{System Specifications}
All models are implemented using Python 3.10.12, PyTorch 2.2.1, and the NeuralOperator package~\cite{neuralop1} version 1.0.2. Experiments are conducted on Ubuntu 22.04.3 using an NVIDIA A40 GPU with 48~GB of memory and approximately 128~GB of system RAM.

\subsection{Evaluation Metrics}

We evaluate the predicted radial velocity using root mean square error (RMSE), root mean gradient square error (RMGSE), and anomaly correlation coefficient (ACC). RMSE measures the magnitude of the prediction error. RMGSE compares the spatial gradients of the prediction and ground truth in the radial, latitudinal, and longitudinal directions, providing greater sensitivity to sharp structures such as shocks~\cite{riley:tilts,mas}. The gradients are computed after completing the radial propagation for each instance. ACC measures the spatial agreement between predicted and ground-truth anomalies relative to their respective means, with higher values indicating stronger agreement in spatial patterns. All these metrics use the velocity fields from the ground truth and predictions in $km/s$.

\section{Results and Discussion}
\label{sec:results}

The results show a consistent improvement from teacher forcing to push-forward training in the autoregressive SFNO. Among the candidate values evaluated for $p_{pf}$, a value of $0.5$ was selected for the push-forward experiments. While both models capture the solar wind radial velocity structure, their errors behave differently as the prediction is propagated outward. The teacher-forced model exhibits increasing error accumulation across the radial domain, whereas push-forward training produces more stable error behavior and maintains lower errors throughout the propagation.

\begin{figure*}[!h]
    \centering
    \includegraphics[width=1\linewidth]{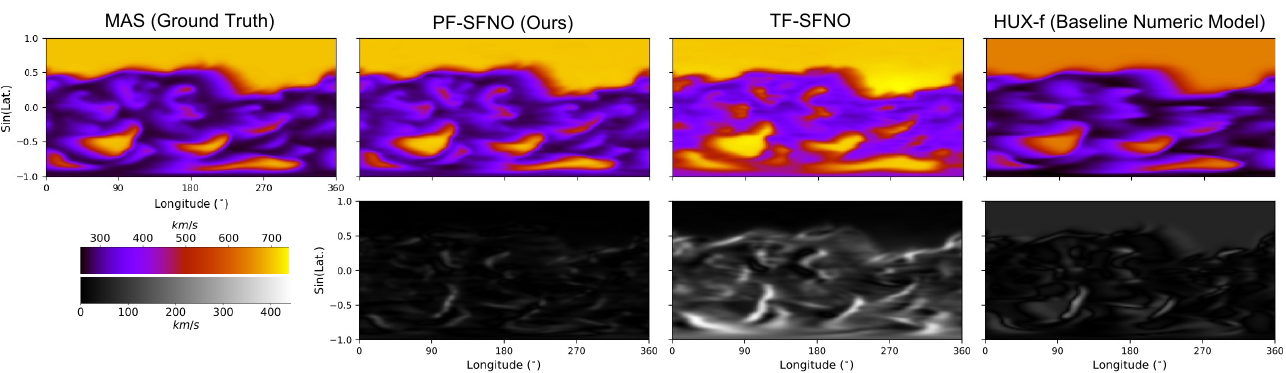}
    \caption{Equiangular projections of solar wind radial velocity at 1.1~AU for Carrington rotation 2149, drawn from the held-out test set unseen during training and validation, and corresponding absolute error using different estimates. The first row shows the predicted velocity fields, while the second row shows the errors. Push-forward (PF-SFNO) provides the closest agreement with the ground truth, while teacher forcing (TF-SFNO) shows increasing error accumulation during radial marching. HUX-f exhibits a background velocity offset due to its simplified acceleration modelling.
}
\label{fig:1au}
\end{figure*}

\begin{figure}[!h]
    \centering
    \includegraphics[width=1\linewidth]{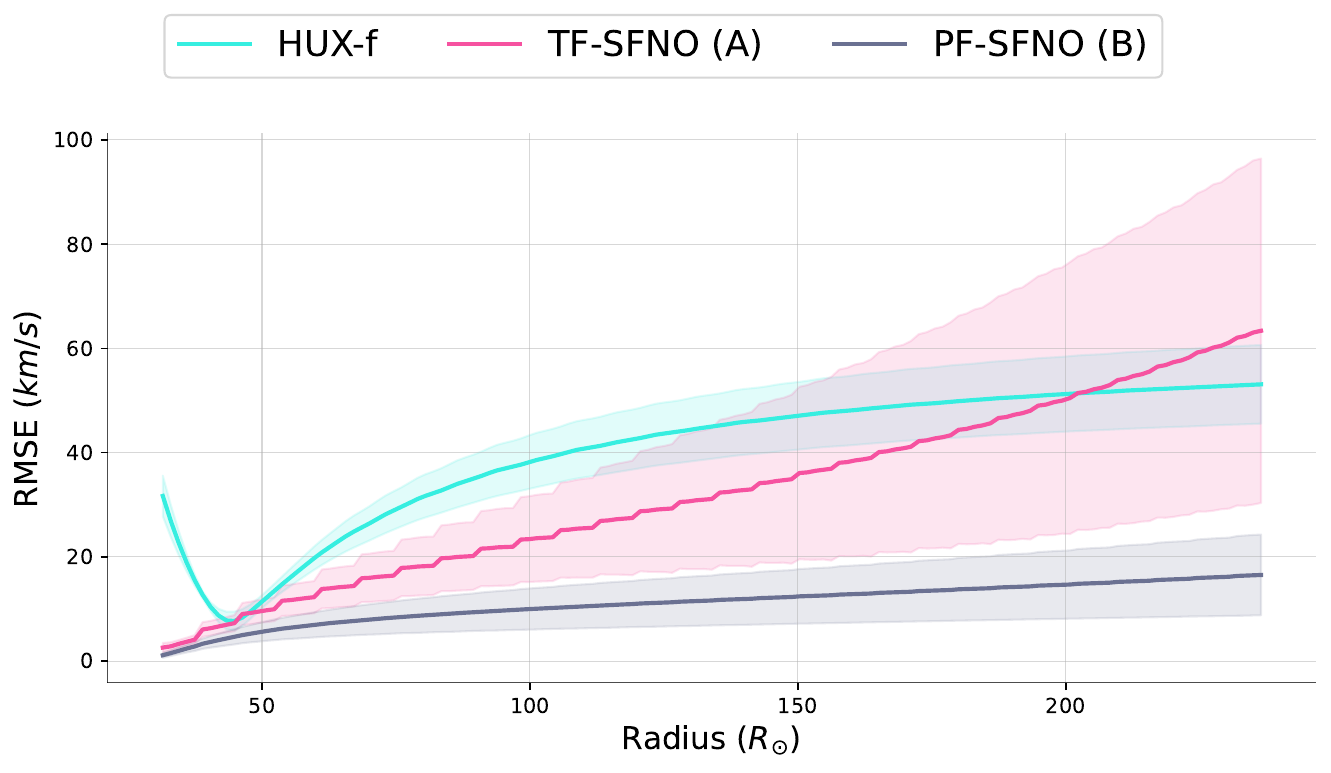}
    \caption{RMSE across the test set as a function of radius for HUX-f, (A) teacher forcing, and (B) push-forward trained SFNOs. Solid lines show the mean and shaded regions the $\pm$ standard deviation. Push-forward produces a smooth error profile, while teacher forcing shows stepwise error accumulation and exceeds HUX-f beyond approximately $202\,\rm{R}_{\odot}$.
}
\label{fig:rmse_radius}
\end{figure}

This difference is evident in the radial RMSE profiles. Push-forward trained SFNO (PF-SFNO) maintains a relatively smooth error profile as the prediction advances from the inner boundary toward 1.1~AU. In contrast, Teacher Forced SFNO (TF-SFNO) exhibits stepwise increases in error corresponding to successive autoregressive prediction steps, indicating the accumulation of errors as the model repeatedly uses its own predictions. TF-SFNO initially has lower RMSE than HUX-f, but its error eventually exceeds that of HUX-f at approximately $202\,\rm{R}_{\odot}$. The corresponding radial error profiles are shown in Fig.~\ref{fig:rmse_radius}.

\begin{figure}[!h]
    \centering
    \includegraphics[width=.97\linewidth]{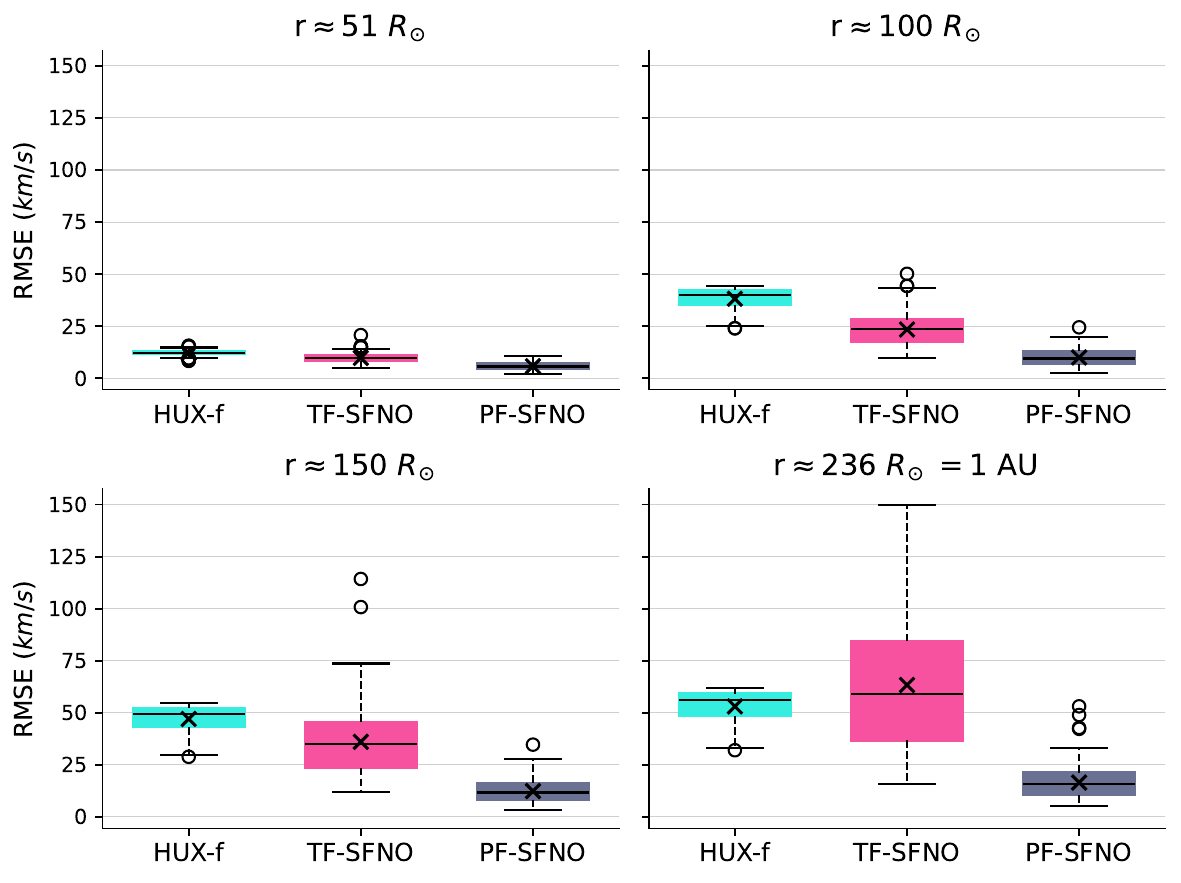}
    \caption{RMSE distributions on the test set at selected radii for HUX-f, TF-SFNO (teacher forcing), and PF-SFNO (push-forward). PF-SFNO maintains lower RMSE across all radii, while TF-SFNO shows more increasing error with further radii.
}
\label{fig:rmse_dist}
\end{figure}

The RMSE distributions at selected radii provide a similar comparison. PF-SFNO maintains lower error distributions than both TF-SFNO and HUX-f across all selected radii. In contrast, the TF-SFNO error distribution becomes increasingly broader and shifts toward larger errors with radial distance, consistent with the accumulation observed in the radial RMSE profile. HUX-f remains comparatively stable across the selected radii, while PF-SFNO maintains consistently lower errors. These distributions are shown in Fig.~\ref{fig:rmse_dist}.

The differences are also apparent in the predicted velocity fields at 1.1~AU, i.e., the last radial shell. PF-SFNO reproduces the large-scale spatial structure of the ground truth with relatively small deviations, while TF-SFNO captures the overall structure but exhibits larger errors associated with radial propagation. HUX-f also reproduces the broad spatial pattern but shows a systematic velocity offset relative to the ground truth, consistent with its simplified acceleration model. The predicted fields and corresponding absolute errors are shown in Fig.~\ref{fig:1au}.

The overall quantitative comparison is consistent with these spatial and radial trends. All metrics are computed over the full radial target domain, from approximately $31\,\rm{R}_{\odot}$ to 1.1~AU, rather than only at the final radial shell. PF-SFNO achieves an RMSE of 11.119, compared with 32.341 for TF-SFNO and 39.929 for HUX-f. It also achieves the lowest RMGSE, indicating improved agreement in spatial gradients, and an ACC of 0.996, indicating strong agreement in the spatial anomaly patterns. Relative to TF-SFNO, push-forward training reduces RMSE by 65.62\% and RMGSE by 47.08\%, while increasing ACC by 3.04\%. The complete metric comparison is reported in Table~\ref{tab:metrics}. Overall, push-forward training improves SFNO accuracy and stability, reducing errors and error accumulation over propagation to 1.1~AU.

\begin{table}[!h]
\centering
\caption{Full-domain test-set comparison of teacher forcing (A) and push-forward (B) trained SFNOs, evaluated across the heliosphere from approximately $31\,\rm{R}_{\odot}$ to 1.1~AU.}
\label{tab:metrics}

\renewcommand{\arraystretch}{1.2}
\setlength{\tabcolsep}{10pt}
\begin{tabular}{l|l|l|l}
\textbf{Metric} & \textbf{RMSE $\downarrow$} & \textbf{RMGSE $\downarrow$} & \textbf{ACC $\uparrow$} \\
\hline
\textbf{HUX-f} & 39.929 & $9.699\times10^{-6}$ & 0.952 \\
\textbf{TF-SFNO (A)} & 32.341 & $4.195\times10^{-6}$ & 0.966 \\
\textbf{PF-SFNO (B)} & 11.119 & $2.220\times10^{-6}$ & 0.996 \\
\textbf{A $\rightarrow$ B Change (\%)} & -65.62\% & -47.08\% & +3.04\% \\
\end{tabular}
\end{table}

\section*{Conclusion}
In this work, we investigated push-forward training for an autoregressive Spherical Fourier Neural Operator (SFNO) surrogate for steady-state solar wind propagation from $30\,\rm{R}_{\odot}$ to 1.1~AU. By introducing model-generated inputs during training, the approach reduces the training-inference gap. Compared with teacher forcing, push-forward training achieved lower RMSE and RMGSE and higher ACC, while producing more stable error behavior across the radial domain. These results demonstrate the potential of push-forward training for long-range autoregressive solar wind prediction. Future work will extend the surrogate to additional solar wind variables, including density, pressure, and magnetic-field components. We also plan to investigate transient events such as CMEs, evaluate additional datasets, and improve long-horizon stability for large-scale ensemble forecasting.

\section*{Acknowledgements}


The data used in this work are publicly available at \url{https://predsci.com/data/runs}.  
The implementations and additional visual results can be accessed at \url{https://github.com/rezmansouri/pf-sfno}. The authors acknowledge support from NASA’s HSO-Connect program (grant 80NSSC20K1285) and from the PSP WISPR contract NNG11EK11I to NRL, provided through subcontract N00173-19-C-2003 to Predictive Science Inc. This work used the PROFLEX-CI GPU computing resources at Georgia State University, which are supported by the U.S. National Science Foundation under Grant No. 2430193.

\bibliographystyle{IEEEtran}
\bibliography{refs}

\end{document}